\documentclass[runningheads]{llncs}

\usepackage[T1]{fontenc}
\usepackage{graphicx}
\usepackage{booktabs}
\usepackage{multirow}
\usepackage{amsmath}
\usepackage{xcolor}
\usepackage{siunitx}
\usepackage[hidelinks]{hyperref}

\newcommand{\benchBatch}{8}

\newcommand{\benchSeq}{8192}

\newcommand{\effLaserEightMemory}{30.79}
\newcommand{\effLaserEightThroughput}{2.88}
\newcommand{\effLaserFourMemory}{21.34}
\newcommand{\effLaserFourThroughput}{3.97}
\newcommand{\effMemoryRatioEight}{5.34}
\newcommand{\effMemoryRatioFour}{3.70}
\newcommand{\effOuroMemory}{5.77}
\newcommand{\effOuroThroughput}{2.64}
\newcommand{\effThroughputLowerEight}{8}
\newcommand{\effThroughputLowerFour}{33}
\newcommand{\effThroughputRatioEight}{1.09}
\newcommand{\effThroughputRatioFour}{1.50}

\newcommand{\expUnmaskedGainFour}{-0.0088}
\newcommand{\expUnmaskedGainFourCI}{[-0.0184,+0.0002]}
\newcommand{\expUnmaskedGainOne}{+0.0220}
\newcommand{\expUnmaskedGainOneCI}{[+0.0103,+0.0338]}
\newcommand{\expUnmaskedInteraction}{-0.0309}
\newcommand{\expUnmaskedInteractionCI}{[-0.0439,-0.0188]}

\newcommand{\maxRerunDeviation}{0.0093}

\newcommand{\mtebDepthContrastiveThreeRun}{+0.0481}
\newcommand{\mtebDepthContrastiveThreeRunCI}{[+0.0369,+0.0593]}
\newcommand{\mtebDepthLaserThreeRun}{+0.0541}
\newcommand{\mtebDepthLaserThreeRunCI}{[+0.0431,+0.0652]}

\newcommand{\mtebExpGainRFourContrastive}{+0.0140}
\newcommand{\mtebExpGainRFourContrastiveCI}{[-0.0017,+0.0296]}
\newcommand{\mtebExpGainROneContrastive}{+0.0485}
\newcommand{\mtebExpGainROneContrastiveCI}{[+0.0327,+0.0650]}
\newcommand{\mtebExpInterContrastive}{-0.0345}
\newcommand{\mtebExpInterContrastiveCI}{[-0.0505,-0.0183]}

\newcommand{\mtebHrmContrastiveDepth}{+0.0897}
\newcommand{\mtebHrmContrastiveDepthCI}{[+0.0767,+0.1030]}
\newcommand{\mtebHrmContrastiveLooped}{0.2002}
\newcommand{\mtebHrmContrastiveNoLoop}{0.1105}
\newcommand{\mtebHrmLaserDepth}{+0.0817}
\newcommand{\mtebHrmLaserDepthCI}{[+0.0677,+0.0957]}
\newcommand{\mtebHrmLaserLooped}{0.2182}
\newcommand{\mtebHrmLaserNoLoop}{0.1365}
\newcommand{\mtebHrmRecipeDeep}{+0.0180}
\newcommand{\mtebHrmRecipeDeepCI}{[+0.0092,+0.0268]}
\newcommand{\mtebHrmRecipeInter}{-0.0081}
\newcommand{\mtebHrmRecipeInterCI}{[-0.0199,+0.0036]}
\newcommand{\mtebHrmRecipeShallow}{+0.0261}
\newcommand{\mtebHrmRecipeShallowCI}{[+0.0177,+0.0346]}
\newcommand{\mtebHuginnContrastiveDepth}{+0.0824}
\newcommand{\mtebHuginnContrastiveDepthCI}{[+0.0714,+0.0936]}
\newcommand{\mtebHuginnContrastiveDose}{+0.0036}
\newcommand{\mtebHuginnContrastiveDoseCI}{[-0.0081,+0.0153]}
\newcommand{\mtebHuginnContrastiveLooped}{0.1330}
\newcommand{\mtebHuginnContrastiveNative}{0.1366}

\newcommand{\mtebHuginnContrastiveNoLoop}{0.0506}
\newcommand{\mtebHuginnLaserDepth}{+0.0460}
\newcommand{\mtebHuginnLaserDepthCI}{[+0.0351,+0.0568]}
\newcommand{\mtebHuginnLaserLooped}{0.1395}
\newcommand{\mtebHuginnLaserNoLoop}{0.0935}

\newcommand{\mtebHuginnRecipeDeep}{+0.0064}
\newcommand{\mtebHuginnRecipeDeepCI}{[-0.0036,+0.0168]}
\newcommand{\mtebHuginnRecipeInter}{-0.0364}
\newcommand{\mtebHuginnRecipeInterCI}{[-0.0485,-0.0244]}
\newcommand{\mtebHuginnRecipeShallow}{+0.0428}
\newcommand{\mtebHuginnRecipeShallowCI}{[+0.0344,+0.0517]}
\newcommand{\mtebLlamaTwinContrastive}{0.1637}

\newcommand{\mtebMeanVsEightB}{+0.0083}
\newcommand{\mtebMeanVsEightBCI}{[-0.0046,+0.0214]}
\newcommand{\mtebMeanVsFourB}{+0.0040}
\newcommand{\mtebMeanVsFourBCI}{[-0.0091,+0.0172]}
\newcommand{\mtebMeanVsOneSevenB}{+0.0238}
\newcommand{\mtebMeanVsOneSevenBCI}{[+0.0095,+0.0386]}

\newcommand{\mtebMeanVsSixB}{+0.0573}
\newcommand{\mtebMeanVsSixBCI}{[+0.0430,+0.0722]}
\newcommand{\mtebMeanVsTwoSixB}{+0.0012}
\newcommand{\mtebMeanVsTwoSixBCI}{[-0.0114,+0.0143]}
\newcommand{\mtebObjDepthInterThreeRun}{+0.0060}
\newcommand{\mtebObjDepthInterThreeRunCI}{[-0.0061,+0.0179]}

\newcommand{\mtebOneSevenBMean}{0.269}
\newcommand{\mtebOneSevenBStd}{0.008}
\newcommand{\mtebQwenEmbFourBContrastive}{0.2725}

\newcommand{\mtebQwenThreeContrastive}{0.2375}

\newcommand{\mtebQwenTwoFiveContrastive}{0.2338}
\newcommand{\mtebReadoutAxisEffect}{+0.0069}
\newcommand{\mtebReadoutAxisEffectCI}{[-0.0040,+0.0184]}
\newcommand{\mtebReadoutBoth}{0.2839}

\newcommand{\mtebReadoutLayer}{0.2501}
\newcommand{\mtebReadoutLayerEffect}{-0.0139}
\newcommand{\mtebReadoutLayerEffectCI}{[-0.0240,-0.0037]}
\newcommand{\mtebReadoutLayerKOne}{0.2640}
\newcommand{\mtebReadoutLayerVsStock}{-0.0194}
\newcommand{\mtebReadoutLayerVsStockCI}{[-0.0310,-0.0075]}

\newcommand{\mtebReadoutLoopsVsBoth}{+0.0094}
\newcommand{\mtebReadoutLoopsVsBothCI}{[-0.0013,+0.0205]}

\newcommand{\mtebReadoutSeq}{0.2863}

\newcommand{\mtebRecipeRFourThreeRun}{+0.0260}
\newcommand{\mtebRecipeRFourThreeRunCI}{[+0.0141,+0.0381]}
\newcommand{\mtebRecipeROneThreeRun}{+0.0200}
\newcommand{\mtebRecipeROneThreeRunCI}{[+0.0108,+0.0295]}
\newcommand{\mtebRetrofitContrastive}{0.1310}

\newcommand{\mtebRetrofitLaserDepth}{-0.0328}
\newcommand{\mtebRetrofitLaserDepthCI}{[-0.0442,-0.0213]}

\newcommand{\mtebSeedMean}{0.293}
\newcommand{\mtebSeedStd}{0.008}

\newcommand{\mtebTFourMean}{0.219}
\newcommand{\mtebTFourStd}{0.007}

\newcommand{\mtebTThreeMean}{0.267}
\newcommand{\mtebTThreeStd}{0.005}

\newcommand{\mtebTTwoMean}{0.239}
\newcommand{\mtebTTwoStd}{0.005}
\newcommand{\mtebTwoSixB}{0.2921}

\newcommand{\publishedFairBaselineSixB}{0.183}

\newcommand{\rerunFourBVsEightB}{+0.0032}
\newcommand{\rerunFourBVsEightBCI}{[-0.0070,+0.0135]}
\newcommand{\rerunUnmaskedEightB}{0.2850}
\newcommand{\rerunUnmaskedFourB}{0.2893}
\newcommand{\rerunUnmaskedSixB}{0.2359}

\newcommand{\ci}[1]{\mbox{#1}}

\newif\ifdraft
\ifdraft
\newcommand{\alnote}[1]{ {\textcolor{orange} { ***Andre: #1 }}}
\newcommand{\jsnote}[1]{ {\textcolor{blue} { ***Jakob: #1 }}}
\newcommand{\aanote}[1]{ {\textcolor{green!60!black} { ***Altin: #1 }}}
\newcommand{\pc}[1]{\textcolor{blue}{#1}}
\newcommand{\tbd}[1]{\textcolor{blue}{\mbox{#1}}}
\else
\newcommand{\alnote}[1]{}
\newcommand{\jsnote}[1]{}
\newcommand{\aanote}[1]{}
\newcommand{\pc}[1]{}
\newcommand{\tbd}[1]{?}
\fi

\begin{document}

\title{Loop2Vec: Depth-Recurrent LLMs as Reasoning Retrievers}
\titlerunning{Loop2Vec}

\author{Jakob Sturm\inst{1,2}\thanks{Equal contribution. Corresponding authors:
\email{jakob.sturm@bmw.de}, \email{altinshazizi@outlook.com}.} \and
Altin Azizi\inst{1,2}\textsuperscript{$\star$} \and
Andre Luckow\inst{3,2} \and
Georg Groh\inst{1}}
\authorrunning{J. Sturm et al.}
\institute{Technical University of Munich, Munich, Germany \and
BMW Group, Munich, Germany \and
LMU Munich, Munich, Germany}

\maketitle

\begin{abstract}
LLM-based retrievers still struggle with reasoning-intensive retrieval. Recent embedders address
this by generating a few continuous thinking tokens before forming the embedding, laying the
reasoning out along the sequence. Depth-recurrent, or looped, LLMs add computation in depth: they apply a shared block of layers several times, refining the hidden state of every
token with each pass. We ask whether this loop can serve as the reasoning computation of an
embedding model. To answer it, we introduce Loop2Vec, which converts looped LLMs into retrievers
with two recipes: contrastive training alone, and with added trace distillation, which distills reasoning
traces into the loop passes following LaSER. Under contrastive conversion, all four looped LLMs become retrievers
in the range of conventional LLM-based ones, and on the three pretrained to recur, the loop
survives conversion and contributes a large share of the score. On two of them (Ouro and HRM), trace distillation adds a gain, as it does for thinking tokens.
Tested within one model (Ouro), loop passes and thinking tokens perform on par, and combining them
adds nothing. Unlike thinking tokens, however, loop passes no longer benefit from reasoning-expanded queries. On \textsc{Bright}, Ouro-1.4B converted with Loop2Vec performs on par with the state-of-the-art LaSER at 4B
and 8B parameters with \effMemoryRatioFour--\effMemoryRatioEight$\times$ less GPU memory, at
\effThroughputLowerEight--\effThroughputLowerFour\% lower throughput.
Pretrained loops thus show the potential to carry the reasoning computation of retrievers.

\end{abstract}

\section{Introduction}\label{sec:intro}

Dense retrieval increasingly builds on large language models (LLMs), which bring broad
knowledge and language understanding to the retriever. Such retrievers are obtained by
converting a generative LLM into an embedding model~\cite{llm2vec,nvembed,qwen3embed}; we refer
to this conversion as LLM2Embed. Despite their strengths,
even LLM-based retrievers struggle on reasoning-intensive benchmarks such as \textsc{Bright}~\cite{bright},
where queries relate to relevant documents only indirectly.

A common remedy is to add a reasoning step before embedding. Pipeline approaches first generate
text from the query, such as a rewrite or a reasoning trace, with one LLM and then encode it with
a separate embedder~\cite{hyde,bgereasoner,bright}. While effective, such
pipelines require GPU memory for both models or time to swap them. Single-model
approaches~\cite{o1embedder} instead keep the LLM generative during LLM2Embed conversion, so one
model both writes the text and embeds it. Latent approaches~\cite{shift,plume}, such as
LaSER~\cite{laser} and GIRCSE~\cite{gircse}, build on this design: they keep the single model but skip
the explicit text and instead produce a few continuous thinking tokens whose hidden states form the embedding.
This is far cheaper than generating a full text~\cite{laser}. While GIRCSE trains these tokens mainly
contrastively, LaSER additionally distills reasoning traces into them and outperforms GIRCSE on
\textsc{Bright}~\cite{laser}.

Depth-recurrent, or looped, LLMs~\cite{ouro,huginn,hrmtext} offer a different starting point than the conventional LLMs
these methods convert. They apply a shared block of
layers several times within one forward pass, so the hidden state of every token is refined
step by step. Each token thus receives more computation at the same
parameter count. For example, Ouro's 1.4B and 2.6B models match conventional 4B and 8B
LLMs~\cite{ouro} with a fraction of the weights to hold in memory. This iterative refinement is commonly viewed as a form
of latent reasoning~\cite{ouro,huginn}, making looped LLMs a natural candidate for reasoning in
embedding models.

To our knowledge, looped LLMs have not been studied as dense retrievers~\cite{rirsurvey}. The closest retrieval
system, ReLoop-UME~\cite{reloopume}, adds recurrence to a conventional multimodal backbone rather than
using one pretrained to recur, and it is untested whether a pretrained loop survives LLM2Embed
conversion.

This paper asks whether \emph{the loop of a depth-recurrent LLM can serve as the reasoning
computation of an embedding model}. To answer it, we introduce Loop2Vec, an LLM2Embed conversion of
looped LLMs in which the loop supplies the reasoning computation. We train it with two recipes:
contrastive learning alone, and with reasoning traces distilled into the loop passes. We apply it to four looped LLMs and ask:
\begin{list}{}{\settowidth{\labelwidth}{\textbf{RQ3}}%
  \setlength{\leftmargin}{\parindent}\addtolength{\leftmargin}{\labelwidth}%
  \addtolength{\leftmargin}{\labelsep}}
\item[\textbf{RQ1}] Does LLM2Embed conversion preserve looped LLMs?
\item[\textbf{RQ2}] Can loop passes take the role of continuous thinking tokens?
\item[\textbf{RQ3}] How do converted looped LLMs compare to state-of-the-art reasoning embedders?
\end{list}
\textbf{RQ1.} All four looped LLMs convert into retrievers that score in the range of conventional
LLM-based ones. On the three pretrained to recur, the
loop survives conversion, whereas on a Llama retrofitted with
recurrence~\cite{retrofit} it does not.
\textbf{RQ2.} As with thinking tokens, trace distillation improves Ouro and HRM over contrastive training, but
the gain rests on the shared block itself rather than on its repetition.
To compare loop passes and thinking tokens within one model, we train Ouro with trace distillation
applied to its loop passes, to thinking tokens, or to both. Loop passes and thinking tokens
perform on par, and combining both adds nothing. A conventional LLM as control indicates that this
match is specific to the loop. Reasoning-expanded queries further improve
LaSER~\cite{laser}, but not Ouro. Together, this suggests that loop passes can take the
role of thinking tokens, although they do not behave identically. \textbf{RQ3.} While the other backbones fall behind,
Ouro-1.4B is on par with LaSER-4B and -8B at \effMemoryRatioFour--\effMemoryRatioEight$\times$
less memory, pointing to the potential of small looped models.
\section{Related Work}\label{sec:related}

Strong dense retrievers are often obtained by converting a generative LLM into an embedding
model~\cite{llm2vec,nvembed,qwen3embed}, yet they struggle on reasoning-intensive benchmarks such
as \textsc{Bright}~\cite{bright}, which require connections that the query does not state. One response is better training data: ReasonIR~\cite{reasonir} and
ReasonEmbed~\cite{reasonembed} construct reasoning-oriented retrieval examples. We keep the data
fixed, using ReasonEmbed's public set, and ask which architecture learns the most from it. To this end, we propose Loop2Vec, extending
LLM2Embed to looped LLMs.

Explicit approaches generate text before encoding, such as a hypothetical document~\cite{hyde}
or a reasoning trace~\cite{rite,bgereasoner}. O1 Embedder~\cite{o1embedder} writes and embeds
the text with one model. They are effective but pay for generation at inference, so we follow latent
approaches, which keep the reasoning in vector form. However, we use explicit traces in two roles: as the teacher signal of
trace distillation and as query expansion (Sect.~\ref{sec:rq2c}). Reasoning rerankers such as
Rank1~\cite{rank1} and ReasonRank~\cite{reasonrank} reason over retrieved candidates in a second
stage, whereas we focus on the first-stage embedding.

In LLM reasoning, Coconut~\cite{coconut} replaces written reasoning with continuous thoughts,
feeding hidden states back instead of writing text. GIRCSE~\cite{gircse} brings this idea to text
embeddings, generating continuous thinking tokens trained with a contrastive objective.
PLUME~\cite{plume} extends this idea to multimodal embeddings. LaSER~\cite{laser} additionally distills reasoning traces
into these tokens and outperforms GIRCSE on \textsc{Bright}, making it the strongest latent
embedder with released checkpoints. We build on LaSER in three ways: we adapt its trace distillation
to the loop (Sect.~\ref{sec:method}), compare loop passes with its thinking tokens
(Sect.~\ref{sec:rq2}), and compare against its checkpoints (Sect.~\ref{sec:rq3}).

Concurrent work refines the supervision of thinking tokens. SHIFT~\cite{shift} replaces LaSER's
alignment losses with next-token reconstruction of the written reasoning, and
RGLT~\cite{rglt} ties its supervision to intermediate retrieval gains. Both change how the latent
states are trained, whereas we change where they come from. Whether such refinements transfer to
the loop is left to future work.

Depth recurrence offers another source of latent states: it applies the same layers repeatedly to
the hidden states, refining the loop state with each pass.
Building on Universal Transformers~\cite{universaltransformer}, looped LLMs are an active line of
research and development, spanning new architectures~\cite{dreamer} and models pretrained at
scale~\cite{nanbeige}. Most,
such as Ouro~\cite{ouro}, Huginn~\cite{huginn}, and HRM-Text~\cite{hrmtext}, are pretrained to
recur, while recurrence can also be retrofitted onto a conventional LLM~\cite{retrofit}; we study
both kinds. In retrieval, ReLoop-UME~\cite{reloopume} adds recurrence to a multimodal encoder and
finds that it can benefit embeddings. Like the retrofit, its encoder is not pretrained to recur.

Mechanistic studies examine how looped LLMs compute internally: Blayney
et~al.~\cite{loopmechanistic} study repeated attention patterns and stages of computation, and
Lu et~al.~\cite{nocot} probe Huginn for latent chains of thought on arithmetic tasks. Such
analyses help explain the strengths and weaknesses of these models. We take a behavioral
perspective instead and study how the loop behaves in retrieval.

\section{Loop2Vec}\label{sec:method}

\begin{figure}[!htb]
\centering
\includegraphics[width=\textwidth]{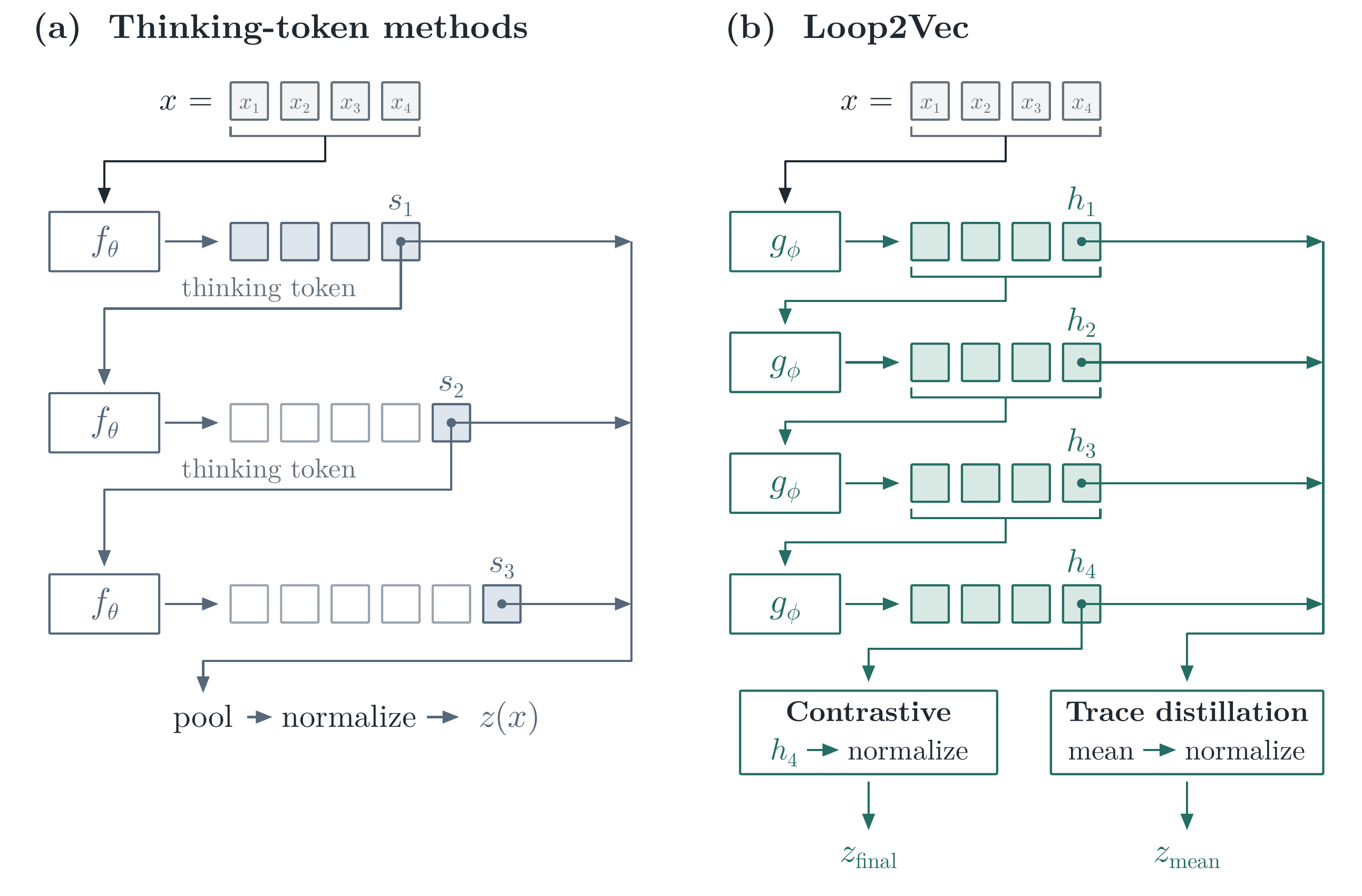}
\caption{Embedding states.
(a) Thinking-token methods~\cite{gircse,laser} append
continuous tokens, producing states $s_m$ at successive positions (here $M{=}3$);
pooling depends on the method. (b) Loop2Vec repeatedly applies shared
layers $g_\phi$ to the input, producing one state $h_r$ per pass at the
same final position (here $R{=}4$). The contrastive configuration reads the
normalized final state; trace distillation reads the
normalized mean of the loop states.
Gray cells are input tokens, filled cells hidden vectors, dots readout states.}
\label{fig:loop2vec}
\end{figure}

Loop2Vec converts a depth-recurrent language model into a dense retriever
by fine-tuning its recurrent computation for query--document matching.
We use two training recipes: \emph{contrastive} learns from retrieval
examples alone, while \emph{trace distillation} also uses written reasoning
traces to supervise the loop states. In both, the converted model forms
retrieval embeddings through its existing loop, without generating
additional tokens (Figure~\ref{fig:loop2vec}).

\subsection{Converting Recurrent Models into Retrievers}
\label{sec:method-encoder}
Depth recurrence repeatedly applies shared layers to the input's hidden
representations, updating them with each pass while the sequence length
stays fixed. Loop2Vec runs these passes over a query or document and
forms an embedding from the resulting states. For an input $x$, let
$h_r(x)$ be the hidden vector at its last non-padding token after pass
$r=1,\ldots,R$ (Figure~\ref{fig:loop-families}), after output normalization. Attention stays causal, so only this token attends to the whole
input. In preliminary experiments, bidirectional attention brought no gain.

Each recipe retrieves with the states it trains. The contrastive recipe
applies its loss to the final state, so it retrieves with
$z_{\mathrm{final}}$, the $L_2$-normalized $h_R$. Trace distillation
supervises every loop state (Sect.~\ref{sec:method-supervision}), so it
retrieves with $z_{\mathrm{mean}}$, the $L_2$-normalized mean of all loop
states, as LaSER does with its thinking-token states. Queries and
documents share the encoder and readout. Documents are encoded in advance
and ranked by cosine similarity to the query.

\subsection{Contrastive Training and Trace Distillation}
\label{sec:method-supervision}
\label{sec:method-laser}

Our \emph{contrastive} recipe trains the encoder to score a relevant
document above competing documents. We use the standard InfoNCE
loss~\cite{infonce}, denoted $\mathcal{L}_{\mathrm{ret}}$, with in-batch
and hard negatives as in dense retrieval~\cite{dpr}. We compute similarities using
$z_{\mathrm{final}}$ and a temperature of $0.02$.

\emph{Trace distillation} uses reasoning traces as supervision. We adapt
LaSER's self-distillation to the loop:
$\mathcal{L}_{\mathrm{distill}}=\mathcal{L}_{\mathrm{ret}}^{\mathrm{latent}}
+\mathcal{L}_{\mathrm{ret}}^{\mathrm{explicit}}
+10\,\mathcal{L}_{\mathrm{out}}+0.1\,\mathcal{L}_{\mathrm{traj}}$~\cite{laser}.
The same encoder processes each training query twice.
The \emph{latent view} sees only the query, forms
$z_{\mathrm{mean}}(q)$, and is trained with the InfoNCE loss
$\mathcal{L}_{\mathrm{ret}}^{\mathrm{latent}}$. The \emph{explicit view}
sees the query followed by a supplied reasoning trace, acts as the
teacher, and is trained with the InfoNCE loss
$\mathcal{L}_{\mathrm{ret}}^{\mathrm{explicit}}$. Both views rank the
same document embeddings, $z_{\mathrm{mean}}(d)$, computed without
traces. Inference uses only the latent view.

Following LaSER, the teacher guides both the pooled query embedding and
the individual states that form it, so each loop state needs a teacher
state. The loop states form a \emph{vertical} trajectory: we read the
same final token position after each recurrent pass
(Figure~\ref{fig:loop2vec}). The teacher states form a \emph{horizontal}
trajectory: we read different token positions along the supplied trace,
all after the final recurrent pass. For a causal backbone, each later
position can use more of the trace. The trajectory ends at an appended
end-of-sequence token, whose $L_2$-normalized state has seen the entire
query and trace and serves as the teacher's embedding in
$\mathcal{L}_{\mathrm{ret}}^{\mathrm{explicit}}$ and
$\mathcal{L}_{\mathrm{out}}$. Along the trace,
we select $R$ states\footnote{We follow LaSER's released rule. We first collect states
at detected paragraph-break tokens and at the trace's last token.
For $M$ latent states ($M=R$ here), we choose $M$ evenly spaced states
from this list. If there are too few, we repeat the last state.} and pair them with the loop states in order,
the first with the first, and so on. The aim is to teach the model to
improve its representation through additional loop passes, using the
written reasoning as guidance.

The two distillation losses, the \emph{output loss}
$\mathcal{L}_{\mathrm{out}}$ and the \emph{trajectory loss}
$\mathcal{L}_{\mathrm{traj}}$, teach the latent view to rank documents
like the teacher. A softmax turns document scores into probabilities,
and a KL divergence matches the latent view's probabilities to the
teacher's, with gradients stopped through the teacher targets.
$\mathcal{L}_{\mathrm{out}}$ compares the pooled query embedding
with the teacher's embedding (temperature $0.02$).
$\mathcal{L}_{\mathrm{traj}}$ does the same for each
$L_2$-normalized loop state and its paired trace state (temperature
$0.05$), averaged over the pairs.

\section{Experimental Setup}\label{sec:setup}
\label{sec:setup-training}\label{sec:setup-eval}

All runs use ReasonEmbed's about 81.7k synthetic training
examples~\cite{reasonembed}, derived from \textsc{Bright}'s documents with
evaluation queries held out. Evaluation is therefore in-domain. We follow LaSER's released code and
settings~\cite{laser} with two exceptions: our traces come from
GPT-4.1-mini, as released with ReasonEmbed, rather than GPT-4o-mini, and
updates use 64 instead of 8 queries.

We fine-tune for one epoch with AdamW (learning rate $10^{-4}$, 10\%
linear warm-up, then linear decay) and LoRA~\cite{lora} ($r{=}64$,
$\alpha{=}32$, dropout 0.1) on attention and feed-forward projections.
Adapters are shared across passes, with full backpropagation through
recurrence. Each update accumulates two contrastive losses over 32
queries, each with its positive and one hard negative.

Inputs use native chat templates with an empty thinking suffix, except for
HRM (native envelope) and the Llama models (plain text). Only queries receive
an instruction, the same generic one across domains. Limits are 512
tokens in training (1024 with traces) and 8192 in evaluation (4096 for
Huginn and HRM). In preliminary experiments, 4096 and 8192 tokens gave
similar scores.

We evaluate on all twelve \textsc{Bright} domains~\cite{bright} with full
corpora and report nDCG@10 ($0$--$1$), averaged over queries within each
domain and then over domains. To match the released baselines' evaluations,
query-specific excluded documents remain ranked, unlike in official
\textsc{Bright} scoring.

Ouro-1.4B's depth--recipe grid and our Qwen3-1.7B LaSER have three runs
(seeds 42--44), reported as mean and sample standard deviation. Others have
one. Differences receive 95\% confidence intervals from
10,000 bootstrap resamples of runs and queries, with query draws shared
across systems and run draws paired for matched ablations. Single-run
intervals omit training variation.

The following subsections add the setup specific to each research question.

\subsection{RQ1: Conversion and Depth Controls}\label{sec:setup-backbones}

\begin{figure}[!h]
\centering
\includegraphics[width=0.85\textwidth]{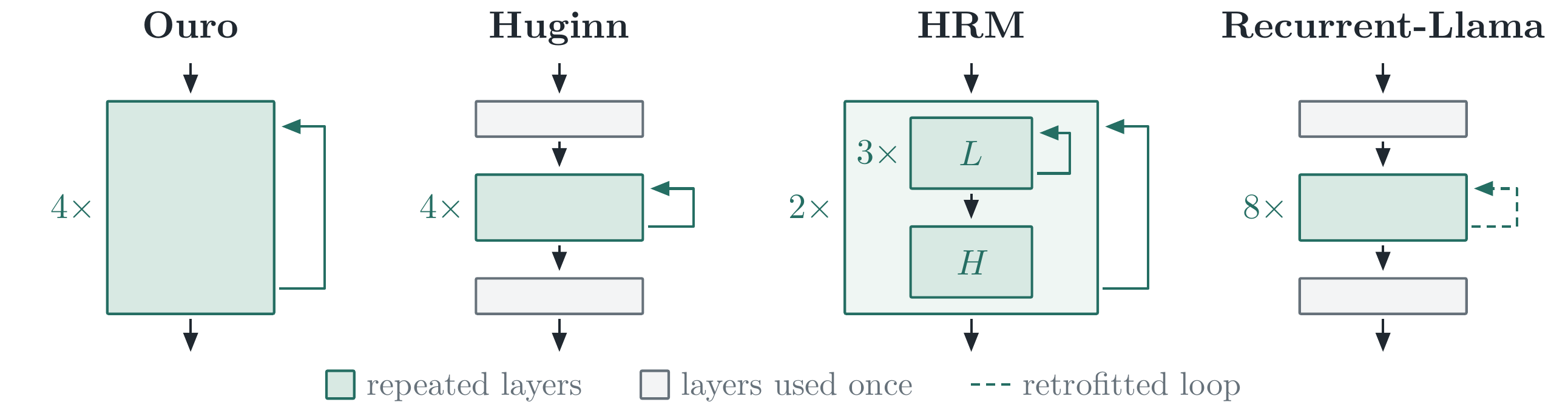}
\caption{Loop layouts of the four looped LLMs. Numbers count passes.
}
\label{fig:loop-families}
\end{figure}

Three families pretrained to recur test conversion across
architectures (Figure~\ref{fig:loop-families}): Ouro~\cite{ouro} (Thinking checkpoints) repeats its full
layer stack; Huginn~\cite{huginn} repeats a core between input and
output layers; and HRM-Text~\cite{hrmtext} (HRM) runs $L$ low-level updates
within each of $H$ high-level cycles and keeps a bidirectional prefix.
Recurrent-Llama-1B~\cite{retrofit} turns layers of a pretrained Llama
into a recurrent core, contrasting recurrence added after pretraining
with recurrence learned during it.
We run Ouro-1.4B in all experiments and Ouro-2.6B to test scaling.
Conventional references are Qwen2.5-1.5B, Qwen3-1.7B, and
Qwen3-Embedding-4B~\cite{qwen3embed}.

Looped runs use each model's recommended depth: $R{=}4$ for Ouro,
$R{=}8$ for the retrofit, and $(H,L){=}(2,3)$ for HRM. Huginn runs at
$R{=}4$ instead of its recommended $R{=}32$ (Sect.~\ref{sec:rq1a}).
To measure the contribution of recurrence, we train a \emph{single-pass
control} of Ouro-1.4B, Huginn, and HRM under both recipes, at $R{=}1$ or
$(H,L){=}(1,1)$. Every run (depth $\times$ training recipe $\times$ seed)
starts from the pretrained weights. We compare the retrofit with its
authors' non-recurrent twin (Llama-twin-1B), which differs in architecture
but shares the training data. As its loop does not survive
conversion (Sect.~\ref{sec:rq1b}), we skip trace distillation.

\subsection{RQ2: Comparing Latent Computation}\label{sec:setup-states}

To compare loop passes with thinking tokens within one model, we vary
where trace distillation is applied. On Ouro-1.4B at $R{=}4$, it
supervises the four loop states, three thinking-token states as in LaSER, or both. \emph{Both} reads the three
token positions after each of the four passes, supervises the per-position
means over passes, and retrieves with their normalized mean.

On Qwen3-1.7B, block states replace the loop states: the last token's
states after layers 7, 14, 21, and 28, each normalized like $h_r$
(Sect.~\ref{sec:method-encoder}). We compare them with thinking tokens (LaSER,
Sect.~\ref{sec:setup-comparison}) and
a final-state control that supervises only the layer-28 state.
Teacher states come from the
final layer.

To test whether explicit reasoning still helps, we replace Ouro-1.4B's
queries at inference with \textsc{Bright}'s Gemini-1.0 reasoning
expansions~\cite{bright}, which restate each query as reasoning. They come
from a different LLM than the training traces (Sect.~\ref{sec:setup-training}).

\subsection{RQ3: Retrieval Quality and Cost}\label{sec:setup-comparison}

We compare with LaSER~\cite{laser}, the strongest latent reasoning
embedder with released checkpoints. We evaluate its 0.6B, 4B, and 8B
checkpoints and train a Qwen3-1.7B version to match Ouro-1.4B's size. Ouro-2.6B is
trained only with trace distillation at $R{=}4$.

We measure peak allocated GPU memory and throughput on one \mbox{H100-80GB}
(BF16, Flash SDPA, batch size \benchBatch{}) with synthetic
\benchSeq{}-token texts. After one warm-up, we take the maximum peak memory
and the mean wall time over three repetitions, including tokenization,
transfers, and encoding. All models run in PyTorch without inference
engines such as vLLM, which may change absolute and relative costs.

\section{Results}\label{sec:results}

\subsection{RQ1: Does LLM2Embed Conversion Preserve Looped LLMs?}\label{sec:rq1}

Conversion preserves a looped LLM only if the result works as a retriever and still relies on
its loop. A model could pass the first test while ignoring its loop, so we check both: whether
converted looped LLMs score like conventional ones (1a), and whether their loop still
contributes (1b).

\subsubsection{1a. Do looped LLMs convert into working retrievers?}\label{sec:rq1a}
\begin{table}[t]
\centering\scriptsize
\caption{\textsc{Bright} nDCG@10 of conventional LLM-based retrievers and of looped LLMs
after contrastive LLM2Embed conversion. $^\dagger$Published by LaSER~\cite{laser}, scaled to
0--1; its contrastive rows are its \emph{Fair Baseline}. Training and evaluation of all unmarked models were done by us.}\label{tab:rq1-range}
\setlength{\tabcolsep}{6pt}
\begin{tabular}{lll}
\toprule
Model & Training & nDCG@10 (SD) \\
\midrule
\multicolumn{3}{l}{\emph{Conventional LLMs}} \\
Qwen3-Embedding-4B & contrastive & \mtebQwenEmbFourBContrastive \\
Qwen3-8B$^\dagger$ & contrastive & 0.257 \\
Qwen3-1.7B & contrastive & \mtebQwenThreeContrastive \\
Qwen2.5-1.5B & contrastive & \mtebQwenTwoFiveContrastive \\
Llama-3.1-8B$^\dagger$ & contrastive & 0.225 \\
Qwen3-0.6B$^\dagger$ & contrastive & \publishedFairBaselineSixB \\
Qwen3-Embedding-4B$^\dagger$ & as released & 0.179 \\
Llama-twin-1B & contrastive & \mtebLlamaTwinContrastive \\
Qwen3-Embedding-0.6B$^\dagger$ & as released & 0.144 \\
Qwen3-Embedding-8B$^\dagger$ & as released & 0.140 \\
\midrule
\multicolumn{3}{l}{\emph{Looped LLMs (Loop2Vec)}} \\
Ouro-1.4B, $R{=}4$ & contrastive & \mtebTThreeMean{} (\mtebTThreeStd) \\
HRM-1B, $(H,L){=}(2,3)$ & contrastive & \mtebHrmContrastiveLooped \\
Huginn-3.5B, $R{=}32$ & contrastive & \mtebHuginnContrastiveNative \\
Huginn-3.5B, $R{=}4$ & contrastive & \mtebHuginnContrastiveLooped \\
Recurrent-Llama-1B, $R{=}8$ & contrastive & \mtebRetrofitContrastive \\
\bottomrule
\end{tabular}
\end{table}

Contrastive training is the established base of LLM2Embed conversion, and trace distillation
builds on it, so contrastive scores give a lower bound on what Loop2Vec achieves.
Huginn scores the same at its recommended depth of $R{=}32$ and at $R{=}4$
(\mtebHuginnContrastiveDose{} \ci{\mtebHuginnContrastiveDoseCI}), so we use the faster $R{=}4$
throughout. After conversion, the looped LLMs span \mtebRetrofitContrastive{} to
\mtebTThreeMean{}, against 0.140 to \mtebQwenEmbFourBContrastive{} for the conventional ones
(Table~\ref{tab:rq1-range}). Both ends sit slightly below their conventional counterparts: no
looped LLM breaks, and none dominates. The spread among the four looped LLMs is about as wide
as the whole conventional range, so the score after conversion reflects the individual
backbone rather than the fact that it loops.

\subsubsection{1b. Does the loop survive conversion?}\label{sec:rq1b}
\begin{table}[t]
\centering\scriptsize
\caption{Depth gain after conversion. \emph{Shallow} is the separately trained single-pass control
(Sect.~\ref{sec:setup-backbones}); for the retrofit, its non-recurrent Llama twin, trained with the same recipe. Under trace distillation, looped models read out the mean of their loop states (Sect.~\ref{sec:method-encoder}), so their gain includes averaging over passes. Gain is looped minus shallow, with 95\% CIs as in Sect.~\ref{sec:setup}. Gray values repeat Table~\ref{tab:rq1-range}.}\label{tab:rq1-depth}
\setlength{\tabcolsep}{6pt}
\begin{tabular}{lllcc}
\toprule
Recipe & Shallow (SD) & Looped (SD) & Gain & 95\% CI \\
\midrule
\multicolumn{5}{l}{\emph{Ouro-1.4B}} \\
contrastive & \mtebTFourMean{} (\mtebTFourStd) & \textcolor{gray}{\mtebTThreeMean{} (\mtebTThreeStd)} & \mtebDepthContrastiveThreeRun & \ci{\mtebDepthContrastiveThreeRunCI} \\
trace distillation & \mtebTTwoMean{} (\mtebTTwoStd) & \mtebSeedMean{} (\mtebSeedStd) & \mtebDepthLaserThreeRun & \ci{\mtebDepthLaserThreeRunCI} \\
\addlinespace
\multicolumn{5}{l}{\emph{Huginn-3.5B}} \\
contrastive & \mtebHuginnContrastiveNoLoop & \textcolor{gray}{\mtebHuginnContrastiveLooped} & \mtebHuginnContrastiveDepth & \ci{\mtebHuginnContrastiveDepthCI} \\
trace distillation & \mtebHuginnLaserNoLoop & \mtebHuginnLaserLooped & \mtebHuginnLaserDepth & \ci{\mtebHuginnLaserDepthCI} \\
\addlinespace
\multicolumn{5}{l}{\emph{HRM-1B}} \\
contrastive & \mtebHrmContrastiveNoLoop & \textcolor{gray}{\mtebHrmContrastiveLooped} & \mtebHrmContrastiveDepth & \ci{\mtebHrmContrastiveDepthCI} \\
trace distillation & \mtebHrmLaserNoLoop & \mtebHrmLaserLooped & \mtebHrmLaserDepth & \ci{\mtebHrmLaserDepthCI} \\
\addlinespace
\multicolumn{5}{l}{\emph{Recurrent-Llama-1B}} \\
contrastive & \textcolor{gray}{\mtebLlamaTwinContrastive} & \textcolor{gray}{\mtebRetrofitContrastive} & \mtebRetrofitLaserDepth & \ci{\mtebRetrofitLaserDepthCI} \\
\bottomrule
\end{tabular}
\end{table}

Table~\ref{tab:rq1-depth} compares each looped LLM with a separately
trained single-pass control. On all three backbones pretrained to recur, the loop improves the
score under both recipes, with intervals excluding zero. The gains of
\mtebHuginnLaserDepth{} to \mtebHrmContrastiveDepth{} amount to roughly a fifth to three fifths
of what each converted model reaches, so a large share of the score comes from running the loop
rather than a single pass. Trained shallow, the models fall behind: under contrastive training,
they span \mtebHuginnContrastiveNoLoop{} to \mtebTFourMean{}, so
Huginn and HRM fall below every conventional retriever in Table~\ref{tab:rq1-range}, and Ouro
below every contrastively trained conventional LLM of 1.5B parameters or more. What the looped LLMs reach, they reach through the
loop. Only the retrofit inverts: Recurrent-Llama-1B scores \mtebRetrofitLaserDepth{}
\ci{\mtebRetrofitLaserDepthCI} below its non-recurrent twin, which suggests that a loop added after
pretraining may not survive conversion.

\subsection{RQ2: Can Loop Passes Take the Role of Continuous Thinking Tokens?}\label{sec:rq2}

Loop passes can take the role of thinking tokens only if they respond to training and input as
thinking tokens do. We compare them in three respects: whether trace distillation improves
looped LLMs as it improves thinking tokens (2a), whether loop passes and thinking tokens perform
on par within the same model (2b), and whether reasoning-expanded queries still help, as
they do for thinking tokens (2c).

\subsubsection{2a. Does trace distillation improve looped LLMs?}\label{sec:rq2a}
\begin{table}[t]
\centering\scriptsize
\caption{Recipe gain: trace distillation minus contrastive training, \textsc{Bright} nDCG@10.
Multi-pass is the looped depth of Table~\ref{tab:rq1-depth} for loop passes and $K{=}3$ thinking
tokens for LaSER ($K{=}0$ in its single-pass row). Difference is multi-pass minus single pass.
Absolute scores in Table~\ref{tab:rq1-depth}. $^\dagger$Published ablation of LaSER on Qwen3-0.6B~\cite{laser},
single runs, scaled to 0--1.}\label{tab:rq2-recipe}
\setlength{\tabcolsep}{5.9pt}
\begin{tabular}{lllll}
\toprule
 & \multicolumn{3}{l}{Loop passes} & Thinking tokens \\
\cmidrule(lr){2-4}\cmidrule(lr){5-5}
Recipe gain & Ouro-1.4B & Huginn-3.5B & HRM-1B & Qwen3-0.6B$^\dagger$ \\
\midrule
Single pass & \mtebRecipeROneThreeRun & \mtebHuginnRecipeShallow & \mtebHrmRecipeShallow & +0.0168 \\
\scriptsize 95\% CI & \scriptsize\ci{\mtebRecipeROneThreeRunCI} & \scriptsize\ci{\mtebHuginnRecipeShallowCI} & \scriptsize\ci{\mtebHrmRecipeShallowCI} & \\
\addlinespace
Multi-pass & \mtebRecipeRFourThreeRun & \mtebHuginnRecipeDeep & \mtebHrmRecipeDeep & +0.0251 \\
\scriptsize 95\% CI & \scriptsize\ci{\mtebRecipeRFourThreeRunCI} & \scriptsize\ci{\mtebHuginnRecipeDeepCI} & \scriptsize\ci{\mtebHrmRecipeDeepCI} & \\
\midrule
Difference & \mtebObjDepthInterThreeRun & \mtebHuginnRecipeInter & \mtebHrmRecipeInter & +0.0083 \\
\scriptsize 95\% CI & \scriptsize\ci{\mtebObjDepthInterThreeRunCI} & \scriptsize\ci{\mtebHuginnRecipeInterCI} & \scriptsize\ci{\mtebHrmRecipeInterCI} & \\
\bottomrule
\end{tabular}
\end{table}

Table~\ref{tab:rq2-recipe} reports the recipe gain on the three backbones pretrained to recur. Trace distillation
improves Ouro by \mtebRecipeRFourThreeRun{} and HRM by \mtebHrmRecipeDeep{}, with intervals
excluding zero. On Huginn, the gain of \mtebHuginnRecipeDeep{} is indistinguishable from zero.
Ouro's gain matches the +0.0251 that LaSER reports for its thinking tokens~\cite{laser}.

The single-pass controls gain as well, by a similar amount or more. The difference between the looped
and single-pass gain is indistinguishable from zero on Ouro and HRM and negative on Huginn
(\mtebHuginnRecipeInter{} \ci{\mtebHuginnRecipeInterCI}). Trace distillation thus improves the
shared block itself rather than its repetition. LaSER's thinking tokens show the same pattern:
most of the gain arises without them (+0.0168), and they add little to it (+0.0083). At a single
pass, both recipes read out the same state, so this row isolates the training signal. In the
multi-pass row, trace distillation also switches to the mean of loop states
(Sect.~\ref{sec:method-encoder}), so the gain there reflects both. That Huginn gains much less from
trace distillation once it loops suggests that the loop and trace distillation carry overlapping
signals.

\subsubsection{2b. Do loop passes and thinking tokens perform on par within the same model?}\label{sec:rq2b}
\begin{table}[t]
\centering\scriptsize
\caption{Where trace distillation is applied, \textsc{Bright} nDCG@10. Configurations as in
Sect.~\ref{sec:setup-states}. $\Delta$ is loop or block states minus the row. Gray values repeat
Table~\ref{tab:rq1-depth}.}\label{tab:rq2-states}
\setlength{\tabcolsep}{6pt}
\begin{tabular}{llcc}
\toprule
Configuration & nDCG@10 (SD) & $\Delta$ & 95\% CI \\
\midrule
\multicolumn{4}{l}{\emph{Ouro-1.4B (looped)}} \\
loop states & \textcolor{gray}{\mtebSeedMean{} (\mtebSeedStd)} & & \\
thinking tokens & \mtebReadoutSeq & \mtebReadoutAxisEffect & \ci{\mtebReadoutAxisEffectCI} \\
both & \mtebReadoutBoth & \mtebReadoutLoopsVsBoth & \ci{\mtebReadoutLoopsVsBothCI} \\
\addlinespace
\multicolumn{4}{l}{\emph{Qwen3-1.7B (conventional)}} \\
block states & \mtebReadoutLayer & & \\
thinking tokens & \mtebOneSevenBMean{} (\mtebOneSevenBStd) & \mtebReadoutLayerVsStock & \ci{\mtebReadoutLayerVsStockCI} \\
final state & \mtebReadoutLayerKOne & \mtebReadoutLayerEffect & \ci{\mtebReadoutLayerEffectCI} \\
\bottomrule
\end{tabular}
\end{table}

In Table~\ref{tab:rq2-states}, we vary where the latent states come from: loop states, thinking
tokens, or both (Sect.~\ref{sec:setup-states}). We run the comparison under trace distillation and on Ouro,
where 2a shows the largest gain from it. Loop states and thinking tokens perform on par: their difference of
\mtebReadoutAxisEffect{} \ci{\mtebReadoutAxisEffectCI} is indistinguishable from zero. Combining
both adds nothing, which suggests that they largely overlap rather than carry complementary
signals.

A tie on its own could also mean that trace distillation reaches the same level wherever it is
applied. We therefore repeat the comparison on the conventional Qwen3-1.7B, with block states in
place of loop states. We compare the effect of placement within each model rather than
absolute scores across the two, so the focus is on where trace distillation is applied, not on
how well each model performs overall. On Qwen3-1.7B, the intermediate states fall behind: block states trail thinking
tokens (\mtebReadoutLayerVsStock{} \ci{\mtebReadoutLayerVsStockCI}) and even the final state
alone (\mtebReadoutLayerEffect{} \ci{\mtebReadoutLayerEffectCI}). The match with thinking tokens
thus appears to be specific to the loop.

\subsubsection{2c. Do reasoning-expanded queries still help?}\label{sec:rq2c}
\begin{table}[t]
\centering\scriptsize
\caption{Expansion gain on Ouro-1.4B: score with reasoning-expanded queries minus
score with the original queries (Sect.~\ref{sec:setup-states}), \textsc{Bright} nDCG@10. Both scores come from the same
trained model. Single pass and multi-pass as in Table~\ref{tab:rq2-recipe}. Difference is
multi-pass minus single pass. Gains are computed against the scores in Table~\ref{tab:rq1-depth}.}\label{tab:rq2-expansion}
\setlength{\tabcolsep}{6pt}
\begin{tabular}{lll}
\toprule
Expansion gain & contrastive & trace distillation \\
\midrule
Single pass & \mtebExpGainROneContrastive & \expUnmaskedGainOne \\
\scriptsize 95\% CI & \scriptsize\ci{\mtebExpGainROneContrastiveCI} & \scriptsize\ci{\expUnmaskedGainOneCI} \\
\addlinespace
Multi-pass & \mtebExpGainRFourContrastive & \expUnmaskedGainFour \\
\scriptsize 95\% CI & \scriptsize\ci{\mtebExpGainRFourContrastiveCI} & \scriptsize\ci{\expUnmaskedGainFourCI} \\
\midrule
Difference & \mtebExpInterContrastive & \expUnmaskedInteraction \\
\scriptsize 95\% CI & \scriptsize\ci{\mtebExpInterContrastiveCI} & \scriptsize\ci{\expUnmaskedInteractionCI} \\
\bottomrule
\end{tabular}
\end{table}

For thinking tokens, LaSER reports that an explicitly rewritten query adds on top of the trained
model at inference, and more so after trace distillation than without it (+0.034 against +0.017
on Qwen3-4B~\cite{laser}). If loop passes take the role of thinking tokens, the same should hold
for the loop. Table~\ref{tab:rq2-expansion} reports the expansion gain on Ouro.

At a single pass, the expansions help under both recipes. This control shows that the expansions are
compatible with the task and helpful for it. Once the model loops, the gain shrinks by a similar amount under both recipes, with intervals
excluding zero, and what remains is indistinguishable from zero. Contrary to LaSER, trace distillation also leaves a smaller gain
than contrastive training, at both depths. Two readings fit: the trained loop may already cover
what the expansions add, in line with the overlap in 2a, or the Loop2Vec model may fail to use explicit
reasoning. Our results do not separate the two.

\subsection{RQ3: How Do Converted Looped LLMs Compare to State-of-the-Art Reasoning Embedders?}\label{sec:rq3}
\begin{table}[t]
\centering\scriptsize
\caption{Comparison with LaSER, \textsc{Bright} nDCG@10. Our evaluation of the released LaSER
checkpoints is within \maxRerunDeviation{} of their published scores~\cite{laser}. $\Delta$ is Ouro-1.4B
minus the row. Gray
values repeat Tables~\ref{tab:rq1-depth} and~\ref{tab:rq2-states}.}\label{tab:rq3-sota}
\setlength{\tabcolsep}{6pt}
\begin{tabular}{lllcc}
\toprule
System & Params & nDCG@10 (SD) & $\Delta$ & 95\% CI \\
\midrule
\multicolumn{5}{l}{\emph{Thinking tokens (LaSER)}} \\
Qwen3-0.6B, released & 0.6B & \rerunUnmaskedSixB & \mtebMeanVsSixB & \ci{\mtebMeanVsSixBCI} \\
Qwen3-1.7B, ours & 1.7B & \textcolor{gray}{\mtebOneSevenBMean{} (\mtebOneSevenBStd)} & \mtebMeanVsOneSevenB & \ci{\mtebMeanVsOneSevenBCI} \\
Qwen3-4B, released & 4B & \rerunUnmaskedFourB & \mtebMeanVsFourB & \ci{\mtebMeanVsFourBCI} \\
Qwen3-8B, released & 8B & \rerunUnmaskedEightB & \mtebMeanVsEightB & \ci{\mtebMeanVsEightBCI} \\
\addlinespace
\multicolumn{5}{l}{\emph{Loop passes (Loop2Vec)}} \\
Ouro-1.4B & 1.4B & \textcolor{gray}{\mtebSeedMean{} (\mtebSeedStd)} & & \\
Ouro-2.6B & 2.6B & \mtebTwoSixB & \mtebMeanVsTwoSixB & \ci{\mtebMeanVsTwoSixBCI} \\
\bottomrule
\end{tabular}
\end{table}

Table~\ref{tab:rq3-sota} compares the converted looped LLMs with LaSER
(Sect.~\ref{sec:setup-comparison}). All looped LLMs here use trace distillation, which performs on par with or
better than contrastive training (Table~\ref{tab:rq2-recipe}). HRM and Huginn fall
behind: at \mtebHrmLaserLooped{} and \mtebHuginnLaserLooped{}, both
score below even the smallest released LaSER model. Ouro-1.4B, in contrast, outperforms LaSER at
a similar size and is on par with the released 4B and 8B models. Beyond
that, size does not help: Ouro-2.6B is on par with Ouro-1.4B, and LaSER-4B with LaSER-8B
(\rerunFourBVsEightB{} \ci{\rerunFourBVsEightBCI}).

Where quality ties, cost does not. At 8192 tokens per text (Sect.~\ref{sec:setup-comparison}), Ouro-1.4B
peaks at \effOuroMemory{}\,GiB of GPU memory against \effLaserFourMemory{} and
\effLaserEightMemory{}\,GiB for LaSER-4B and -8B, that is \effMemoryRatioFour{} and
\effMemoryRatioEight$\times$ less. With four passes per token,
its throughput is lower, \effOuroThroughput{} against \effLaserFourThroughput{} and
\effLaserEightThroughput{} texts per second. Against LaSER-8B, this cost is small
(\effThroughputRatioEight$\times$); against LaSER-4B, it is notable
(\effThroughputRatioFour$\times$). Given the right base model, Loop2Vec can thus yield
competitive retrievers at lower memory.

\section{Conclusion}\label{sec:conclusion}

We asked whether the loop of a depth-recurrent LLM can serve as the reasoning computation of an
embedding model. For backbones pretrained to recur, our results suggest that it can. Converted with
Loop2Vec, all four tested looped LLMs become working retrievers, and on the three pretrained to recur, a
large share of the score comes from running the loop. Trace distillation improves Ouro and HRM as it
improves thinking tokens, and within Ouro, loop passes and thinking tokens perform on par and
appear to largely overlap, whereas the intermediate states of a conventional LLM fall behind. The two do not
behave identically, though: reasoning-expanded queries help thinking tokens but no longer
help once Ouro loops. In practice, Ouro-1.4B is on par with LaSER-4B and -8B at
\effMemoryRatioFour--\effMemoryRatioEight$\times$ less memory, at \effThroughputLowerEight--\effThroughputLowerFour\% lower
throughput. Pretrained
loops thus show the potential to carry the reasoning computation of retrievers.

\paragraph{Limitations and future work.}
The retrofit result rests on a single model whose recurrence training was shorter than that of the
other looped LLMs, which may explain its failure as well as the late addition of the loop; further
retrofits would separate the two. In 2b, one looped LLM faces one conventional LLM, and most cells
are single runs, so ``on par'' means indistinguishable at this resolution. Comparing Loop2Vec on a
looped LLM with LaSER on a conventional LLM pretrained with equal data and settings would separate
architecture effects from training deviations. Which mechanisms inside
the looped LLMs determine how well they perform with Loop2Vec remains open. The larger batch size
(Sect.~\ref{sec:setup-training}) may slightly favor our models over the released LaSER
checkpoints, but not our Qwen3-1.7B LaSER. The influence of hyperparameters is not studied and remains future work. It
may be largest for the combined setting in 2b, which deviates most from LaSER through its
additional teacher-student connections and could thereby affect the overlap conclusion. Whether
the trained loop already covers what the expansions add or fails to use them calls for probing
the loop states, and whether other teacher or expansion traces change the picture, for LaSER as
for Loop2Vec, remains future work. Finally, a
comparison with SHIFT~\cite{shift}, which refines LaSER's supervision of latent states, would show
whether such refinements transfer to the loop.

\paragraph{Use of Generative AI Tools.}
Generative AI tools were used to assist with language editing and drafting. The authors verified
all technical claims, numbers, and citations, and are solely responsible for the final content.

\bibliographystyle{splncs04}
\bibliography{refs}

\end{document}